\documentclass[runningheads]{llncs}

\def\anonymous{0}

\usepackage{amsfonts,amssymb,amsmath}
\usepackage{cite}
\usepackage{xcolor,comment}
\usepackage{multirow}
\usepackage{siunitx}
\usepackage[hidelinks]{hyperref}
\usepackage{pgfplots}
\usepackage[misc]{ifsym} 
\usepackage{float}
\usepackage{array}

\pgfplotsset{compat=1.18} 
\usepgfplotslibrary{groupplots}

\newcommand{\R}{\mathbb{R}}
\newcommand{\calG}{\mathcal{G}}

\newcommand{\act}{\vartriangleright}

\DeclareMathOperator{\SE}{SE}

\DeclareMathOperator{\grad}{grad}

\DeclareMathOperator*{\eig}{eig}

\DeclareMathOperator*{\tr}{tr}
\DeclareMathOperator{\Aut}{Aut}
\DeclareMathOperator*{\Aff}{Aff}
\DeclareMathOperator*{\Isom}{Isom}
\begin{document}

\title{Differential Invariant Model Discovery\\ using Gauge Derivatives}
\newcommand{\repeatthanks}{\textsuperscript{\thefootnote}}
\if\anonymous0
    \author{
        Remco Spelthan\textsuperscript{(\Letter)}\thanks{Equal contribution}\inst{1} \and 
        Gijs Bellaard\repeatthanks\inst{1} \and 
        Barry Koren\inst{1} \and 
        Timo Deist \inst{2} \and 
        Maxim Pisarenco\inst{1,2} \and 
        Remco Duits\inst{1}
    }
    \authorrunning{R. Spelthan, G. Bellaard et al.}
    \institute{CASA, Department of Mathematics and Computer Science, Eindhoven University of Technology \\
    \email{\{r.spelthan, g.bellaard, b.koren, m.pisarenco, r.duits\}@tue.nl} \and Diagnostics and Data Science, Research, ASML \\
    \email{\{maxim.pisarenco, timo.deist\}@asml.nl}}
\else
    \author{Anonymous}
    \institute{Anonymous Institute}
    \authorrunning{Anonymous}
\fi

\maketitle

\begin{abstract}
Differential operator discovery (as a special case of model discovery) focuses on discovering an underlying differential operator from measurements.
Differential operators that respect a group of symmetries (such as translations and rotations) are known as differential invariants.
We build on scale space theory and its gauge frames to enrich the field of differential invariant discovery. 
Namely, we generalize \emph{gauge frames} to Riemannian manifolds equipped with an affine connection, unifying many previous approaches. 
We subsequently use these gauge frames to create differential invariants by considering derivatives in the directions specified by the gauge frame, called \emph{gauge derivatives}.
With gauge derivatives as our ``building blocks'' we facilitate the efficient discovery of more complex differential invariants.
To demonstrate our approach, we show experimentally that we can (re)discover a classical corner detector on $\R^2$ and vesselness filters on $\SE(2)$.
\end{abstract}

\section{Introduction}\label{sec:introduction}

Differential operator discovery (as a special case of model discovery) focuses on discovering an underlying differential operator from measurements.
More specifically, we assume we have measurements $u, y \in C^\infty(\R^n)$ that obey an unknown, possibly non-linear, differential operator $D : C^\infty(\R^n) \to C^\infty(\R^n)$:
\begin{equation} \label{eq:unknown_pde}
    y  = D(u, \nabla u, \nabla^2 u , \dots), 
\end{equation}
where $\nabla^m u$ denotes all $m$-th order coordinate derivatives of $u$.
The aim is to identify the operator $D$ from the data $u, y$.

Common differential operators on $\R^n$ in physics and image processing are \emph{equivariant} to rotations and translations~\cite{granik2020transformational}.
Differential operators that respect a group of symmetries are known as \emph{differential invariants} \cite{olver1995equivalence,florack1992scale}.
We only consider scalar-valued differential invariants.

Examples of differential invariants on $\R^n$ respecting rotations and translations are the Laplacian $\Delta f := \sum_{i=1}^n (\partial_{x^i})^2 f$ and the squared gradient $\|\grad f\|^2 := \sum_{i=1}^n (\partial_{x^i} f )^2$.
Or, more exotically, the \emph{cornerness}\cite{florack1992scale} $\tilde\kappa f := f_2^2 f_{11} - 2 f_1 f_2 f_{1 2} + f_1^2 f_{22}$ and the related \emph{isophote curvature}\cite{koenderink1987representation} $\kappa f := \tilde\kappa f/(f_{1}^2 + f_{2}^2)^{3/2} $ of a grayscale image on $\R^2$, with shorthand $f_i := \partial_{x^i} f=\frac{\partial f}{\partial x^{i}}$.

We aim to discover a differential invariant from input-output relations only.
With coordinate derivatives $\partial_{x^i}$ as building blocks, the optimization wastes time on operators that are not even differential invariants.
Taking simple differential invariants that can be assembled into any other as building blocks restricts the search to operators that respect the underlying symmetries.

This is where \emph{gauge derivatives} \cite{koenderink1987representation,florack1992scale,fels1999moving,duits2016locally,terhaarromeny2003front}  enter: they are simple differential invariants that can build any other differential invariant~\cite[Thm.11.4]{fels1999moving}.
Gauge derivatives are not the only option;\cite{florack1992scale,ballerin2026discovering} construct specific contractions of coordinate derivatives on $\R^n$ that respect rotations and translations
However, gauge derivatives are tangible and generalize straightforwardly.

To explain gauge derivatives we start with an example on $\R^2$.
Consider a signal $f : \R^2 \to \R$.
Using its gradient we can create a \emph{gauge frame} $v_1, v_2 : \R^2 \to \R^2$ defined by $v_1(x) = R_{\pi/2} v_2(x) $ and $v_2 := \grad f / \| \grad f\|$, where $R_{\pi/2}$ is the ninety-degree counterclockwise rotation matrix.
For now, let us  assume that the gradient does not vanish.
Think of both $v_1$ and $v_2$ as (column) vector fields.
Then the gauge frame forms an orthonormal basis of $\R^2$ at every point, where $v_1$ points along and $v_2$ across local structures.

\begin{figure}[t]
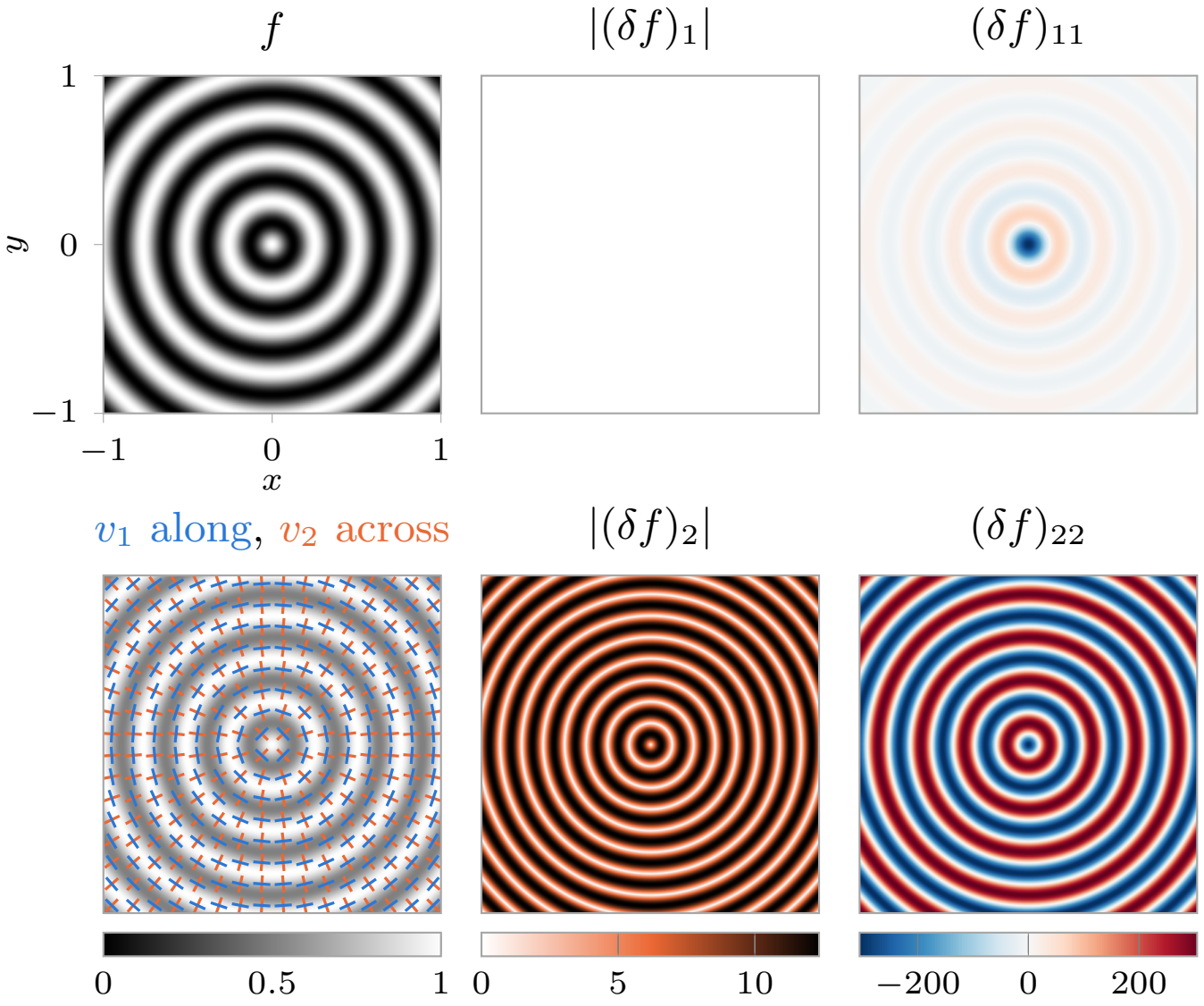

    \centering
\providecommand{\rtwodata}{fig/r2_gauge_derivatives}%
\input{\rtwodata/ranges.tex}%
\input{\rtwodata/colormaps.tex}%
\definecolor{frameblue}{HTML}{2A78D6}%
\definecolor{frameorange}{HTML}{EB6834}%
\pgfplotsset{
  colormap={firstorder}{rgb255=(255,255,255) rgb255=(235,104,52) rgb255=(0,0,0)},
  rtwo panel/.style={
    width=\rtwopanel, height=\rtwopanel, scale only axis,
    xmin=-1, xmax=1, ymin=-1, ymax=1,
    hide axis, enlargelimits=false, axis on top,
    title style={font=\footnotesize, yshift=-1ex},
    after end axis/.code={
      \draw[black!35, line width=0.4pt] (rel axis cs:0,0) rectangle (rel axis cs:1,1);
    },
  },
  rtwo colorbar/.style={
    colorbar style={
      hide axis=false, axis line style={draw=none},
      height=0.07*\rtwopanel, yshift=0.5em,
      tick label style={font=\scriptsize},
    },
  },
}%
\providecommand{\rtwopanel}{2.5cm}%
\providecommand{\rtwoimage}[1]{%
  \addplot graphics[xmin=-1, xmax=1, ymin=-1,
                    ymax=1] {\rtwodata/#1.png};}%
\begin{tikzpicture}
  \begin{groupplot}[
    group style={group size=3 by 2, horizontal sep=0.3cm, vertical sep=1.2cm},
    rtwo panel,
  ]
    \nextgroupplot[title={$f$}, hide axis=false, axis line style={draw=none},
                   xtick={-1,0,1}, ytick={-1,0,1}, tick align=outside, tick pos=left,
                   major tick length=2pt, tick style={black!35},
                   tick label style={font=\scriptsize}, label style={font=\scriptsize},
                   xlabel={$x$}, ylabel={$y$}, xlabel shift=-4pt, ylabel shift=-6pt]
    \rtwoimage{f}

    \nextgroupplot[title={$|(\delta f)_1|$}]
    \rtwoimage{first_1}

    \nextgroupplot[title={$(\delta f)_{11}$}]
    \rtwoimage{second_11}

    \nextgroupplot[title={\textcolor{frameblue}{$v_1$ along},
                          \textcolor{frameorange}{$v_2$ across}},
                   colormap/blackwhite, point meta min=0, point meta max=1,
                   colorbar horizontal, rtwo colorbar, colorbar style={xtick={0,0.5,1}}]
    \rtwoimage{f_faded}
    \addplot[frameorange, line width=0.6pt, quiver={u=\thisrow{dx}, v=\thisrow{dy}}]
      table {\rtwodata/frame_1.dat};
    \addplot[frameblue, line width=0.6pt, quiver={u=\thisrow{dx}, v=\thisrow{dy}}]
      table {\rtwodata/frame_2.dat};

    \nextgroupplot[title={$|(\delta f)_2|$}, colormap name=firstorder,
                   point meta min=0, point meta max=\firstmax,
                   colorbar horizontal, rtwo colorbar]
    \rtwoimage{first_2}

    \nextgroupplot[title={$(\delta f)_{22}$}, colormap name=RdBu,
                   point meta min=-\secondmax, point meta max=\secondmax,
                   colorbar horizontal, rtwo colorbar]
    \rtwoimage{second_22}
  \end{groupplot}
\end{tikzpicture}
    \caption{Gauge frame $v_1$, $v_2$ of the signal $f(x,y) = \tfrac{1}{2} + \tfrac{1}{2} \cos(\omega r)$ (where $r^2 = x^2 + y^2$ and $\omega = 8\pi$) and a selection of gauge derivatives.}
    \label{fig:gauge_derivatives_r2}
\end{figure}

Now, using this gauge frame, we define the first-order gauge derivatives by $(\delta f)_i := (\grad f)^\top v_i$ and the second-order gauge derivatives by $(\delta f)_{i j} := v_i^\top (H f) v_j$, where $(H f)_{ij} = \partial_{x^i} \partial_{x^j} f$ is the Hessian matrix. 
The higher order derivatives go analogously.
In other words, gauge derivatives are components of the derivative tensors expressed in the gauge frame basis.
In Figure \ref{fig:gauge_derivatives_r2} we have visualized this gauge frame and a selection of gauge derivatives.

We will not speak of `derivatives in gauge coordinates' as they are in general not coordinate derivatives.
Furthermore, they do not necessarily satisfy equations such as $(\delta f)_{i j} = (\delta(\delta f)_i)_j$, in contrast to coordinate derivatives.

To show the expressiveness of  gauge derivatives we will restate the aformentioned differential invariants, i.e. the Laplacian, squared gradient, cornerness, and isophote curvature, in terms of gauge derivatives on $\R^2$.
One has: $\Delta f = (\delta f)_{11} + (\delta f)_{22}$, $\| \grad f \|^2 = (\delta f)_2^2$, $\tilde\kappa f = (\delta f)_{11} (\delta f)_2^2 $, and $\kappa f = - (\delta f)_{11} / (\delta f)_2 $.

Given that these gauge derivatives are so effective in succinctly creating differential invariants on $\R^2$, we generalize them to the more general setting of Riemannian manifolds and use them for differential invariant discovery.

%



The main contributions of this article are:
    \begin{itemize}
        \item We generalize gauge frames to Riemannian manifolds. Previous works \cite{franken2009crossing,duits2016locally,vandenberg2024geodesic,sherry2026diffusion} generalized gauge frames to the Lie groups $\SE(2)$ and $\SE(3)$, and the position-orientation spaces $\mathbb{M}_2$ and $\mathbb{M}_3$, where $\mathbb{M}_d := \R^d \times S^{n-1}$ .
        \item Using  such frames, we generalize gauge derivatives to Riemannian manifolds.
        \item We show that the generalized gauge derivatives are equivariant to a natural group of symmetries.
        \item We use gauge derivatives to perform differential invariant discovery. Specifically, we show that we can (re)discover a classical corner detection method on $\R^2$ \cite{terhaarromeny2003front} and vesselness filters on $\SE(2)$ \cite{frangi1998multiscale,hannink2014crossing,duits2016locally,franken2009crossing}.
    \end{itemize}

\section{Preliminaries}
\subsubsection{Model Discovery.}
Model discovery seeks an expression $\hat{y}$ that matches the measurement $y$ as closely as possible.
We do this by \emph{symbolic regression}~\cite{schmidt2009, cranmer2023interpretable}, which searches over mathematical expressions built from a small set of operators and terminals for the one that best fits the data.

The \emph{terminals} are the quantities the model may depend on: real constants and, classically, the signal $u$ and its coordinate derivatives $\partial_{x^{i_1}} \cdots \partial_{x^{i_m}} u$.
The \emph{operators} combine them, e.g. $\{+, -, \times, \div, (\cdot)^2\}$.
We use gauge derivatives $(\delta f)_{i_1,\ldots, i_m}$ as terminals, so every candidate respects the symmetries by construction.

Every candidate expression $\hat{y}$ is represented as a tree whose leaves are terminals and whose internal nodes are the operators mentioned. 
For example, the cornerness $(\delta f)_{11} (\delta f)_2^2$ is the tree: $\times\big((\delta f)_{11}, \mathrm{square}((\delta f)_2)\big)$.

This combinatorial problem requires a discrete search, standardly genetic programming~\cite{john1992genetic}, which evolves a population of trees by mutation (e.g. replacing a node, inserting or deleting an operator, or perturbing a constant), crossover (exchanging subtrees between two trees), and selection based on fitness.
PySR~\cite{cranmer2023interpretable} is an open-source Python package which implements this approach.

In PySR, \emph{complexity} $K$ of an expression tree is measured as the number of nodes. 
After the search, PySR returns a Pareto front of expressions with the lowest mean squared error (MSE) per complexity~\cite{cranmer2023interpretable}.
Differential invariants expressed in gauge derivatives generally have a lower complexity than when expressed in coordinate derivatives.

\subsubsection{Differential Geometry.}
The \emph{adjoint} of a linear map $A : V \to V$ on an inner product space $(V, \calG)$ is the map $A^* : V \to V$ such that $\calG(A u, v) = \calG(u, A^* v)$ for all $u, v \in V$.

We denote the tangent bundle of a smooth manifold $M$ with $T M$, and the cotangent bundle with $T^* M$.
Let $T^{(p,q)} M := (TM)^{\otimes p} \otimes (T^* M)^{\otimes q}$ denote the $(p,q)$-tensor bundle. 
Define $\Gamma(T^{(p,q)}M)$ as the set of sections of the tensor bundle $T^{(p,q)}M$. Specific examples are vector fields $\Gamma(TM)$, covector fields $\Gamma(T^*M)$, and linear map fields $\Gamma(T^{(1,1)}M)$.
For any diffeomorphism $\varphi : M \to M$ we let $\varphi_* : \Gamma(T^{(p,q)}M) \to \Gamma(T^{(p,q)}M)$ denote the induced pushforward of tensor fields.

A positive definite and symmetric tensor field $\calG \in \Gamma(T^*M \times T^*M)$ is called a \emph{Riemannian metric}, i.e., it is an inner product attached at every point.
Let $\Isom(\calG)$ denote the group of automorphism $\varphi : M \to M$ that preserve the metric $\calG$, that is $\phi_* \calG = \calG$.

The gradient $\grad f \in \Gamma(TM)$ of a scalar field $f : M \to \R$ is dependent on a metric tensor field $\mathcal{G}$ on the manifold $M$, and is uniquely defined by $\mathcal{G}(\grad f, X) = X f$ for all vector fields $X$.

An \emph{affine connection} $\nabla : \Gamma(TM) \times \Gamma(TM) \to \Gamma(TM)$ \cite{jost2005riemannian} is an extra structure on a manifold that allows us to take derivatives of vector fields.
The connection induces the \emph{covariant derivative} $\nabla :  \Gamma(TM) \times \Gamma(T^{(p,q)} M) \to \Gamma(T^{(p,q)} M)$ on tensor fields.
By leaving the first slot of the covariant derivative empty, it can be seen as a mapping $\nabla : \Gamma(T^{(p,q)} M) \to \Gamma(T^{(p,q + 1)} M)$.
We let $\Aff(\nabla)$ denote the group of automorphism $\varphi : M \to M$ that preserve the connection $\nabla$, that is $\nabla \circ \varphi_* = \varphi_* \circ \nabla$ where we interpret $\nabla$ and $\varphi_*$ as operators on tensor fields.
Or, using the pushforward of connections \cite[Lem.4.37]{lee2018riemannian}, $\varphi_* \nabla = \nabla$.

The \emph{Levi-Civita connection} $\nabla^\calG$ induced by a metric $\calG$ is the unique metric-compatible and torsion-free connection \cite[Thm.5.10]{lee2018riemannian}.

If a manifold $M$ is endowed with both a metric $\calG$ and a connection $\nabla$ they induce the \emph{connection Laplacian} $\Delta : \Gamma(T^{(p,q)} M) \to \Gamma(T^{(p,q)} M)$, which is a natural generalization of the standard Laplacian to tensor fields; that is, it measures deviation from the local mean.
It is defined by $\Delta := \tr_\calG \nabla^2$.
The trace here is the contraction of the two covariant derivative slots using the metric $\calG$.

\section{Gauge Frames}

Broadly speaking, a \emph{gauge frame} is an ordered basis of orthonormal vectors $v_1(p)$, $\dots$, $v_n(p)$ at every point $p \in M$ in some $n$-dimensional space $M$, that is in some way intrinsically obtained from a signal $f : M \to \R$. 
Before we formalize this in full generality, it helps to first consider gauge frames on standard Euclidean space $M = \R^n$.

\subsection{On Euclidean Space}

Assume that we have a scalar signal $f_0 : \R^n \to \R$. 
The signal can be badly behaved, so the first thing we do is regularize it by convolving with a Gaussian: $f_t := G_t * f_0$ where $G_t(x)=e^{-\|x\|^2 / 4 t} / (4\pi t)^{\frac{n}{2}}$ and $t > 0$.
For reasons that will become clear shortly, we call this \emph{inner regularization}.
The scale $t$ need not be chosen by hand: in the spirit of Lindeberg's scale selection principle \cite{lindeberg1998feature}, one can, for example, take $t$ to maximize the energy $E(t) := \int (t\,\Delta f_t)^2$.
Through this regularization, we will assume that we have \emph{smooth} signal, and we write $f = f_t$.

Now, to obtain a gauge frame $v_1(x), \dots, v_n(x) \in \R^n$ at a point $x \in \R^n$ from the smooth signal $f$ we consider the symmetric \emph{structure tensor} defined by $(S f)_{\rho} (x) = G_\rho * ((\grad f) (\grad f)^\top) \in \R^{n \times n}$ and take its eigenbasis pointwisely:
\begin{equation} \label{eq:first_order_frame}
     v_1, \dots, v_n = \eig\ (S f)_{\rho}.
\end{equation}
Because the structure tensor is symmetric its eigenvalues are real and the eigenvectors orthonormal.
We order the eigenbasis by \emph{increasing} eigenvalue and normalize the eigenvectors to unit length.
Using this ordering convention, the first vector of the frame $v_1$ points along local structures.

The parameter $\rho > 0$ is called the \emph{outer regularization parameter}.
The outer regularization is necessary whenever $n > 2$; without it the structure tensor would be rank 1 and we could not single out enough distinctive eigenvectors.
Moreover, the outer regularization \emph{does not} reduce to inner regularization of $f$, i.e. $(S f)_\rho \neq S(f_\rho)$ since $f \mapsto S(f)$ is a nonlinear mapping.  

Another way to obtain a gauge frame is by considering the symmetric \emph{Hessian} matrix and taking its eigenbasis pointwisely:
\begin{equation} \label{eq:second_order_frame}
    v_1, \dots, v_n = \eig\ ((H f)^\top (Hf))_{\rho}.
\end{equation}

\subsection{On Riemannian Manifolds}

We want to generalize gauge frames to spaces other than $\R^n$.
We start by noticing that there is a clear commonality between the structure tensor and Hessian approach on $\R^n$ which we can immediately abstract and generalize.
Namely, both methods find an eigenbasis of a \emph{self-adjoint} linear map $A : V \to V$, on an inner product space $V$.
Thus we can generalize directly to Riemannian manifolds:

\begin{definition}[Frame from Self-Adjoint Field]
    Let $A \in \Gamma(T^{(1,1)}M)$ be a self-adjoint linear map field on a $n$-dimensional Riemannian manifold $(M, \calG)$.
    We assume $A$ has a \emph{simple spectrum} everywhere, i.e. it has $n$ distinct eigenvalues.
    We can derive an orthonormal frame $v_1, \dots, v_n \in \Gamma(TM)$ from this field by taking its eigenbasis pointwisely and ordering by \emph{increasing} eigenvalue:
    \begin{equation} \label{eq:generalized_hessian_frame}
        v_1, \dots, v_n = \eig A.
    \end{equation}
\end{definition}

Consequently, if we have a principled way of creating a self-adjoint field $A$ from a signal $f$ on a Riemannian manifold $M$ we can construct a gauge frame.
We continue by listing two ways of obtaining self-adjoint fields from signals, and ways of creating new fields from existing ones.
These ingredients can then be combined in arbitrary ways at will.

The first field is the generalization of the unregularized structure tensor.
\begin{definition}[Unregularized Structure Field]
    Let $f \in C^1(M)$ be a continuously differentiable function on a Riemannian manifold $(M, \calG)$.
    We define the self-adjoint \emph{Unregularized Structure Field} $S f := \grad f \otimes d f \in \Gamma(T^{(1,1)} M)$.
\end{definition}

Working in a coordinate frame $\partial_i:=\partial_{x^{i}}=\frac{\partial}{\partial x^i}$, the components of this field are  $ (S f)_i^j = g^{jk} (\partial_k f) (\partial_i f)$.
Recall that the unregularized structure field has rank 1, and again full rank can be obtained by regularization.

The second field is the 
generalization of the Hessian matrix field.

\begin{definition}[Hessian Field]
    Let $f \in C^2(M)$ be a twice continuously differentiable function on a Riemannian manifold $(M, \calG)$ equipped with a connection $\nabla$.
    We define the \emph{Hessian field} $H f := \nabla \grad f \in \Gamma(T^{(1,1)} M)$.
\end{definition}

The components of this field are $(H f)_{i}^j := \partial_i(g^{jk} \partial_k f) + \Gamma_{i l}^j g^{lk} \partial_k f$, where $\Gamma_{ij}^k$ are the (Christoffel) coefficients of the connection defined by $\nabla_{\partial_i} \partial_j = \Gamma_{ij}^k \partial_k$.
The Hessian field, in contrast to the unregularized structure field, is \emph{not} necessarily self-adjoint.
So, before we can use it to create a gauge frame we need to process it further.
For completeness, the following lemma gives sufficient conditions for when the Hessian is self-adjoint.

\begin{lemma}
    Let $f \in C^2(M)$ be a twice continuously differentiable function on a Riemannian manifold $(M, \calG)$ equipped with a connection $\nabla$.
    If the connection is metric-compatible and torsion-free then the Hessian field is self-adjoint.
\end{lemma}
\begin{proof}
    Assuming the connection is metric-compatible $Z \calG(X, Y) = \calG(\nabla_Z X, Y) + \calG(X, \nabla_Z Y)$ and torsion-free $\nabla_X Y - \nabla_Y X  - [X, Y] = 0 $, we need to show that the Hessian field is self-adjoint $\calG( (H f) X, Y) = \calG(X, (H f) Y)$. We remind the reader that $\calG(\grad f, X) = X f$.
    Using metric compatibility and the definition of the gradient one can check that $\calG( (H f) X, Y) = X(Y f) - (\nabla_X Y) f$.
    Applying torsion-freeness, this is equal to $Y(X f) - (\nabla_Y X) f=\calG(X, (H f) Y)$.
    \qed
\end{proof}

Next we discuss several methods of creating a new tensor field from an existing one (denoted by $A$).
The first is by regularization, inspired by the outer regularization of the structure tensor. Later methods include symmetrization. 

\begin{definition}[Regularized Field]
    Let $A \in \Gamma(T^{(p,q)} M)$ be a tensor field on a Riemannian manifold $(M, \calG)$ with connection $\nabla$.
    The metric and the connection induce the \emph{
    Laplacian} $\Delta := \tr_\calG \nabla^2 $.
    We define the \emph{regularized field} $A_\rho := e^{\rho \Delta} A$.
\end{definition}

Next we show that the regularization nicely preserves the self-adjointness of the operator.   

\begin{lemma}
    Consider a Riemannian manifold $(M, \calG)$ with a metric-compatible connection $\nabla$.
    Then $(A^*)_\rho = (A_\rho)^*$ for any $A \in \Gamma(T^{(1,1)} M)$.
\end{lemma}

\begin{proof}
    By definition of the adjoint $\calG(A X, Y) = \calG(X, A^* Y)$ for all vector fields $X, Y$. 
    Differentiating both sides with another vector field $Z$ and using the metric-compatibility of $\nabla$ we get
    \begin{equation}
    \begin{split}
        &\calG( (\nabla_Z A) X, Y) 
        + \calG(  A \nabla_Z X, Y) 
        + \calG( A X, \nabla_Z Y) \\
        &= \calG(\nabla_Z X, A^* Y)
        + \calG(X, (\nabla_Z (A^*)) Y)
        + \calG(X, A^* \nabla_Z Y).
    \end{split}
    \end{equation}
    Again, by definition of the adjoint, we can cancel out some equal terms on both sides and find for all vector fields $X,Y$ that
    \begin{equation}
        \calG( (\nabla_Z A) X, Y) = \calG(X, (\nabla_Z(A^*)) Y),
    \end{equation}
    which 
    implies that $\nabla_Z(A^*) = (\nabla_Z A)^*$.
    Given that the connection Laplacian is $\Delta = \tr_\calG \nabla^2$ we also have  $(\Delta A)^* = \Delta(A^*)$.
    So, taking the adjoint commutes with the generator $\Delta$, which implies, assuming uniqueness of the flow, that taking the adjoint also commutes with the evolution operator $e^{\rho \Delta}$, i.e. $(A^*)_\rho = (A_\rho)^*$.
    \qed
\end{proof}

Regularization is a way of making the spectrum of a self-adjoint field simple almost everywhere.
The set of self-adjoint linear maps on a vector space with a non-simple spectrum has Lebesgue measure zero, 
meaning that almost all self-adjoint maps have simple spectra.
We can expect that after regularization the field settles on generic self-adjoint maps everywhere, and in that sense the field has a simple spectrum almost everywhere.


Besides regularization we can employ two more operations: we can take
compositions of $A$ and its adjoint $A^*$.
For example, we can construct self-adjoint operators $(A + A^*)/2$, $A^* A$, or $A A^*$, providing 
different eigenbases.

To summarize, we suggest the following gauge frames on Riemannian manifolds with a metric-compatible connection.
\begin{definition}[Gauge Frames on Riemannian Manifolds] \label{def:gauge_frame_riemannian_manifold}
    Let $f : M \to \R$ be a sufficient differentiable function on a Riemannian manifold $(M, \calG)$ equipped with a metric-compatible connection $\nabla$.
    We define 3 types of gauge frames:
    \begin{itemize}
        \item $\eig\ (S f)_\rho$; the eigenbasis of the regularized structure field.
        \item $\eig\ ((H f)^* (H f))_\rho$; the regularized right-singular vectors of the Hessian field.
        \item $\eig\ ((H f) (H f)^*)_\rho$; the regularized left-singular vectors of the Hessian field.
    \end{itemize}
\end{definition}

\begin{remark} (Relation to previous work). \\
    On Lie groups with left-invariant metrics the models relate to exp curve fits \cite{duits2016locally} of the 1st and 2nd order, but here we rather focus on the actual underlying general tool: \emph{the connection}.
    On $M=\mathbb{R}^{d}$ the Hessian is already self-adjoint (i.e. symmetric) and thereby $\eig H f$, $\eig (Hf)^\top (H f)$, and $\eig (H f) (H f)^\top$ all coincide. 
\end{remark}

\section{Gauge Derivatives on Riemannian Manifolds}

In the previous section we have described how one can obtain a gauge frame from a smooth signal on a Riemannian manifold in an intrinsic manner.
Using this frame we can now define what a gauge derivative is in this more general setting of Riemannian manifolds.

\begin{definition}[Gauge Derivatives] \label{def:gauge_derivatives}
    Let $(M,\calG)$ be an $n$-dimensional Riemannian manifold equipped with a connection $\nabla$. 
    Let $f \in C^\infty(M)$ be a smooth scalar field. 
    Let $v_1, \dots, v_n \in \Gamma(T M)$ be a gauge frame of $f$ (Def. \ref{def:gauge_frame_riemannian_manifold}).
    We define the \emph{gauge derivative} $(\delta f)_{i_1,\ldots, i_m} \in C^\infty(M) $ with \emph{signature} $i_1,\ldots, i_m$ as 
    \begin{equation} \label{NCD}
        (\delta f)_{i_1,\ldots, i_m} = (\nabla^m f)(v_{i_1}, \ldots , v_{i_m}).
    \end{equation}
\end{definition}

\begin{example} (Example on $\mathbb{R}^2$)
    isophote curvature $\kappa f$ of a grayscale image $f : \R^2 \to \R$ is expressed as $\kappa f = (\delta f)_{11} / (\delta f)_2 $ if the gauge frame equals  $\eig Sf$.
\end{example}

\begin{example} (Example on $\SE(2)$) 
    Convexity $\mathcal{C}$, structureness $\mathcal{S}$, anisotropy $\mathcal{R}$, vesselness $\mathcal{V}$ ~\cite{frangi1998multiscale,hannink2014crossing,duits2016locally,franken2009crossing} of an orientation score $f \colon \SE(2) \to \R$ are now just:
    \begin{equation} \label{eq:V}
    \begin{gathered}
        \mathcal{C} = (\delta f)_{22} + (\delta f)_{33}, \qquad
        \mathcal{S} = (\delta f)_{11}^2 + \mathcal{C}^2, \qquad
        \mathcal{R} = (\delta f)_{11} / \mathcal{C},
        \\[1ex]
        \mathcal{V} = \operatorname{UnitStep}(\mathcal{C})
            \exp\!\Bigl(-\tfrac{\mathcal{R}^2}{2\sigma_1^2}\Bigr)
            \Bigl(1 - \exp\!\Bigl(-\tfrac{\mathcal{S}}{2\sigma_2^2}\Bigr)\Bigr).
    \end{gathered}
    \end{equation}
    where $\sigma_1$ and $\sigma_2$ set the scales at which $\mathcal{R}$ and $\mathcal{S}$ affect $\mathcal{V}$, respectively.
\end{example}

\begin{theorem}[Gauge Derivatives are Equivariant] \label{eq:gauge_derivatives_equivariant}
    Let $(M,\calG)$ be a Riemannian manifold equipped with a connection $\nabla$. 
    Gauge derivatives (according to our Def. \ref{def:gauge_derivatives}) are equivariant with respect to the group $\Isom(\calG) \cap \Aff(\nabla)$.
\end{theorem}

\begin{proof}
    Every step along the way towards the gauge derivative was done in a coordinate-free manner.
    Here with ``step'' we mean constructing the self-adjoint field, taking adjoints, regularizing, creating the gauge frame $v_i$ by taking the eigenbasis, taking the $m$'th covariant derivative, and finally contracting with the gauge frame $v_i$.
    So each step respects the inherent symmetries of the objects we used at that step; in either the metric $\calG$ or the connection $\nabla$.
    Thus, in total, the whole pipeline then  respects the symmetries in their intersection.
    \qed
\end{proof}

\begin{corollary} \label{cor:LC} 
    If $\nabla$ is metric-compatible and torsion-free, i.e. $\nabla = \nabla^\calG$ is the Levi-Civita connection \cite[Thm.5.10]{lee2018riemannian}, then the gauge derivatives are equivariant with respect to $\Isom(\calG)$.
\end{corollary}

\begin{proof}
    By naturality of the Levi-Civita Connection \cite[Prop.~5.13]{lee2018riemannian}, one has $\varphi_* \nabla^{\calG} = \nabla^{\varphi_*\calG} $ for any diffeomorphism $\varphi : M \to N$.
    So, specifically, if $\varphi \in \Isom(\calG)$, i.e. $\varphi_* \calG = \calG$, we have $\varphi_* \nabla^{\calG} = \nabla^{\calG}$, showing that $\varphi \in \Aff(\nabla^\calG)$.
    In other words, $\Isom(\calG) \subseteq \Aff(\nabla^{\calG})$, meaning $\Isom(\calG) = \Isom(\calG) \cap \Aff(\nabla^\calG)$.
    \qed
\end{proof}

For example, in the case of $M=\R^n$ with its standard metric and connection,
the gauge derivatives respect the group of rigid motions (rotations, translation, and reflections), showing that they are differential invariants.
Another example is the (hyper)sphere $M=S^n$, again with its standard metric and connection. 
In that case the gauge derivatives respect the group of rotations and reflections.

\subsection{Symmetry Group of Gauge Derivatives on Lie Groups}

We have discussed gauge derivatives and their symmetry group on general Riemannian manifolds.
We can specialize this setting further to the case where $M = G$ is a Lie group of finite dimension.
In this context, it is common to consider a left-invariant metric $\calG$ and the \emph{$0$-Cartan-Schouten connection} \cite{cartan1926geometry,vandenberg2024geodesic,sherry2026diffusion}.
The $0$-Cartan-Schouten connection $\nabla^{[0]}$ is the affine connection defined by $\nabla^{[0]} X = 0$ for left-invariant vector fields $X$.
This connection is left-invariant, metric-compatible, and \emph{curvature-free}, i.e., the curvature tensor is identically 0.
In that sense it can be considered a natural substitute of the Levi-Civita connection of a left-invariant metric on a Lie group, which is left-invariant, metric-compatible, and \emph{torsion-free}.


Now, in this specific Lie group setting we can characterize $\Isom(\calG) \cap \Aff(\nabla^{[0]}) $ as the following proposition will show.

\begin{proposition} \label{prop:Cartan}
    Consider a connected Lie group $G$ with a left-invariant metric $\calG$ and the $0$-Cartan-Schouten connection $\nabla^{[0]}$.  
    We have the characterization
    \begin{equation}
         \Isom(\calG) \cap \Aff(\nabla^{[0]}) = G \rtimes \{\varphi \in \Aut(G) \mid \varphi_* \calG_e = \calG_e\},
    \end{equation}
    with the action on $G$ being $ (h, \varphi) \act g = h \varphi(g) $.
\end{proposition}
I.e., the symmetry group $\Isom(\calG) \cap \Aff(\nabla^{[0]})$ consists of left-translations and automorphisms $\varphi : G \to G$ that preserve the metric:  $\varphi_*|_e : \frak{g} \to \frak{g} $ preserves $\calG_e$.
\begin{proof}
    We start by showing that $\Aff(\nabla^{[0]}) = G \rtimes \Aut(G)$.
    Firstly, both left-translations and automorphisms are in $\Aff(\nabla^{[0]})$ as they  preserve left-invariance of vector fields.
    Therefore, it remains to show  that a generic map $\tilde \varphi \in \Aff(\nabla^{[0]})$ is in $G \rtimes \Aut(G)$.
    We can always ``recenter'' $\tilde \varphi$ by composing it with a left-translation by $\tilde \varphi(e)^{-1} \in G$.
    Call the resulting map $\varphi$ thus satisfying $\varphi(e)=e$.
    Since $\varphi \in \Aff(\nabla^{[0]})$, it preserves parallelism of vector fields, which in this case are left-invariant vector fields, so $\varphi$ preserves left-invariance of vector fields.
    Integral curves of left-invariant vector fields are of the form $t \mapsto g \exp(t X)$ for $g \in G$ and $X \in \frak{g}$, where $\exp : \frak{g} \to G$ is the Lie group exponential.
    So, $\varphi$ thus also preserves the form of these integral curves: $\varphi(g \exp(t X)) = \varphi(g) \exp(t\ d\varphi_e X)$.
    On connected Lie groups we conclude that $\varphi(g_2 g_1) = \varphi(g_2) \varphi(g_1)$ as every group element can be written as the product of exponentials \cite{varadarajan1984lie}.
    So, $\varphi \in \Aut(G)$, and, undoing the centering, $\tilde \varphi \in G \rtimes \Aut(G)$.
    Now we consider $\Isom(\calG)$.
    Again, left-translations preserve the metric as it is left-invariant, so we only need to trim $\varphi \in \Aut(G)$ to metric preserving maps. 
    By left-invariance of $\mathcal{G}$ one has
    $\varphi_* \calG = \calG \Leftrightarrow \varphi_* \calG_e = \calG_e$.
    \qed
\end{proof}

\section{Experiments}
The key idea we propose is to replace the coordinate-based differential operators $\partial_{x^{i_1}} \dots  \partial_{x^{i_m}} f$ in differential operator discovery by gauge derivatives
$(\delta f)_{{i_1} \ldots {i_m}}$ relative to some gauge frame $v_1, \dots, v_n$.
We test this in a \emph{rediscovery} setting: we generate a target $y$ by applying a known differential invariant to an image and check whether we can recover the invariant given our operator library.

\subsection{Setup}

PySR's terminals are all gauge derivatives $(\delta f)_{i_1 \ldots i_m}$ up to order $m = 3$ (including $(\delta f) = f$ with scale $\sigma$) and real constants, combined with the operators $\{+, -, \times, \div, (\cdot)^2\}$, with a maximum expression complexity of $\mathrm{K}=25$.
This gives $15$ gauge derivatives plus a constant on $\R^2$ and $40$ plus a constant on $\SE(2)$.
Thereby, the space of expression trees over which model discovery optimizes contains roughly $\num{4.1e+28}$ expressions on $\R^2$ and $\num{5.0e+33}$ on $\SE(2)$.

We use PySR with a population size of $50$, and default settings otherwise.
The discovered scale $\hat\sigma$ is optimized outside of PySR.
In each round, PySR runs a single iteration on the gauge derivatives at the current scale, after which we optimize $\hat\sigma$ for all expressions with Brent's method~\cite{brent2013algorithms} in $\log\sigma$, minimizing the MSE.
We repeat this for $50$ iterations in both the $\R^2$ and $\SE(2)$ experiments.
The tables show the Pareto front of the last round, each expression with its own $\hat\sigma$.
We report the relative MSE, $\sum (y-\hat y)^2 / \sum y^2$, since it is independent of the magnitude of the target and therefore comparable across targets.
\subsection{Differential invariants on $\R^2$}
\begin{figure}[h]
    \centering
    \providecommand{\figwidth}{\textwidth}
\begin{tikzpicture}
\pgfplotsset{
  imgax/.style={axis equal image, scale only axis, ticks=none,
    width=0.22\figwidth, height=0.15\figwidth,
    axis line style={line width=0.4pt}, font=\footnotesize,
    title style={at={(0,1)}, anchor=south west, inner sep=1pt, yshift=1pt, font=\scriptsize}},
}
\begin{axis}[imgax, name=p0, xmin=0, xmax=256, ymin=0, ymax=256,
    title={Input $f$}]
  \addplot graphics[xmin=0, xmax=256, ymin=0, ymax=256] {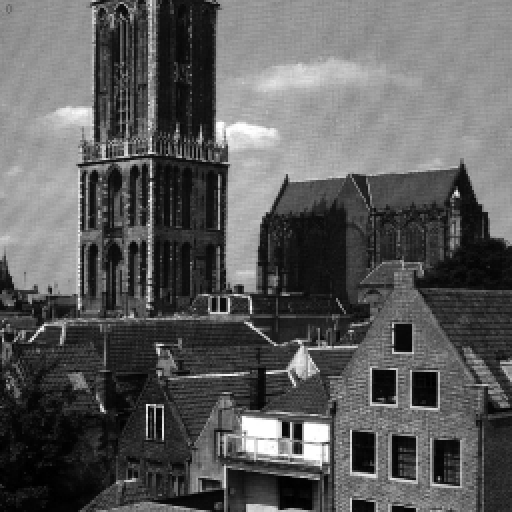};
\end{axis}
\begin{axis}[imgax, name=p1, at={(p0.north east)}, anchor=north west, xshift=0.02\figwidth, xmin=0, xmax=256, ymin=0, ymax=256,
    title={Target $y$}]
  \addplot graphics[xmin=0, xmax=256, ymin=0, ymax=256] {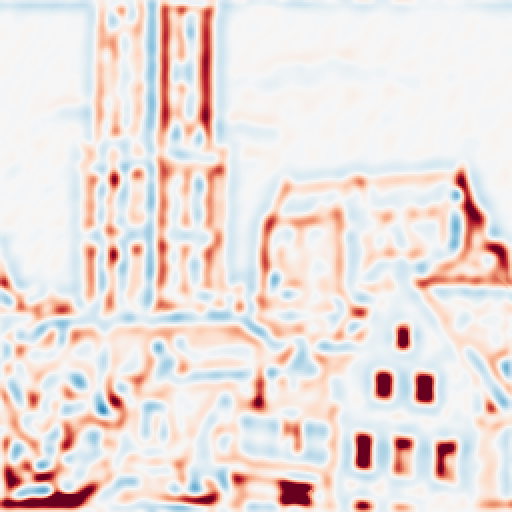};
\end{axis}
\begin{axis}[imgax, name=p2, at={(p1.north east)}, anchor=north west, xshift=0.02\figwidth, xmin=0, xmax=256, ymin=0, ymax=256,
    title={Discovered $\hat{y}$}]
  \addplot graphics[xmin=0, xmax=256, ymin=0, ymax=256] {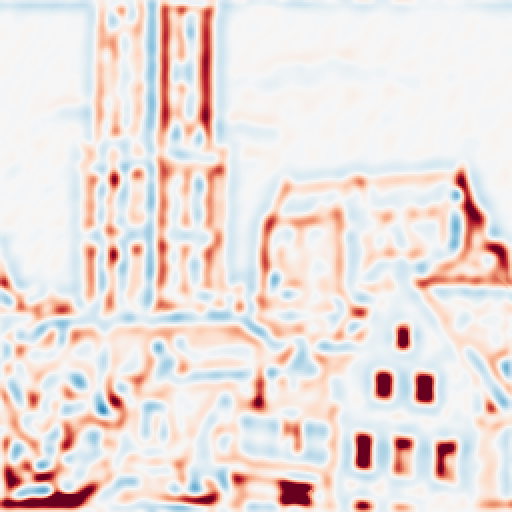};
\end{axis}
\begin{axis}[name=cb, at={(p2.north east)}, anchor=north west, xshift=0.02\figwidth,
    scale only axis, width=0.02\figwidth, height=0.15\figwidth, font=\scriptsize,
    xmin=0, xmax=1, ymin=-0.1256, ymax=0.1256, xtick=\empty, yticklabel pos=right,
    scaled y ticks=false, axis line style={line width=0.4pt}, tick style={line width=0.4pt}]
  \addplot graphics[xmin=0, xmax=1, ymin=-0.1256, ymax=0.1256] {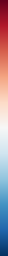};
\end{axis}
\end{tikzpicture}
    \caption{Discovery of gain-invariant variant of cornerness on $\R^2$. 
    }
    \label{fig:r2_discovery}
\end{figure}

We consider the cornerness, the Laplacian and a gain-invariant variant of cornerness $\big((\delta f)((\delta f)_{11} + (\delta f)_{22}) - (\delta f)_1^2\big) / (\delta f)^2$ at scale $\sigma = 3$ (Table~\ref{tab:corner_detectors}).
All 3 are discovered exactly, with $\hat\sigma = 3.00$ using the Euclidean metric and its Levi-Civita connection. 
Fig.~\ref{fig:r2_discovery} shows the invariant target, where the discovered $\hat y$ equals ~$y$.
\begin{table*}[h]
    \centering
    \setlength{\tabcolsep}{5pt}
\renewcommand{\arraystretch}{1.10}
\sisetup{
  exponent-product = {\scriptstyle\times},
  exponent-base    = {\scriptstyle 10},
  tight-spacing    = true,
}
\begin{tabular}{c S[table-format=1.2] S[table-format=1.2e-2] S[table-format=2.0] l}
    Target $y$ &$\hat{\sigma}$ & \text{Rel.\ MSE} & \shortstack[c]{K} & \text{Discovered} $\hat{y}$ \\
    \hline
    \multirow{3}{*}{$\displaystyle (\delta f)_{11} \cdot (\delta f)_{2}^2$} & 3.00 & 0.00e+00 & 4 & $\displaystyle \left((\delta f)_{2}\right)^2  \cdot  (\delta f)_{11}$ \\
       & 3.01 & 5.15e-01 & 3 & $\displaystyle (\delta f)_{11}  \cdot  0.0015$ \\
       & 1.10 & 1.00e+00 & 1 & $\displaystyle -9.45 {\scriptstyle \times 10^{-8}}$ \\
    \hline
    \multirow{2}{*}{$\displaystyle (\delta f)_{11} + (\delta f)_{22}$} & 3.00 & 0.00e+00 & 3 & $\displaystyle (\delta f)_{22} + (\delta f)_{11}$ \\
       & 2.90 & 1.54e-01 & 1 & $\displaystyle (\delta f)_{22}$ \\
    \hline
    \multirow{3}{*}{$\displaystyle \frac{(\delta f)_{11}+(\delta f)_{22}}{(\delta f)}-\frac{(\delta f)_{1}^2}{(\delta f)^2}$} & 3.00 & 3.67e-15 & 10 & $\frac{
\left((\delta f)_{11}+(\delta f)_{22}\right)
-
\left(\frac{\left((\delta f)_1\right)^2}{(\delta f)}\right)
}{
(\delta f)
}$

 \\
       & 3.02 & 2.44e-03 & 5 & $\displaystyle \left((\delta f)_{22} + (\delta f)_{11}\right)  \,/\,  (\delta f)$ \\
       & 2.85 & 9.39e-02 & 3 & $\displaystyle (\delta f)_{22}  \,/\,  (\delta f)$ \\
\end{tabular}

    \caption{
        Differential invariants on $\R^2$ discovered by symbolic regression. Pareto fronts show candidate expressions $\hat{y}$, Gaussian scales $\hat{\sigma}$, relative MSEs, and complexities $\mathrm{K}$.
        For all three targets we successfully discover the differential invariant.
    }
    \label{tab:corner_detectors}
\end{table*}

\subsection{Differential invariants on $\SE(2)$}
We take the green channel of a retinal image, apply Contrast Limited Adaptive Histogram Equalization (CLAHE)~\cite{180895.180940}, invert it, and mask it to the field of view. 
We lift it to an orientation score with $8$ orientations using cake wavelets~\cite{franken2009crossing}, and keep the real part.
We work on a $64 \times 64$ patch of the image with all orientations.

\begin{figure}[h]
    \centering
    \providecommand{\figwidth}{\textwidth}
\begin{tikzpicture}
\pgfplotsset{
  imgax/.style={axis equal image, scale only axis, ticks=none,
    width=0.165\figwidth, height=0.16\figwidth,
    axis line style={line width=0.4pt}, font=\footnotesize,
    title style={at={(0,1)}, anchor=south west, inner sep=1pt, yshift=1pt, font=\scriptsize}},
}
\begin{axis}[imgax, name=p0, xmin=0, xmax=565, ymin=0, ymax=565,
    title={Preprocessed}]
  \addplot graphics[xmin=0, xmax=565, ymin=0, ymax=565] {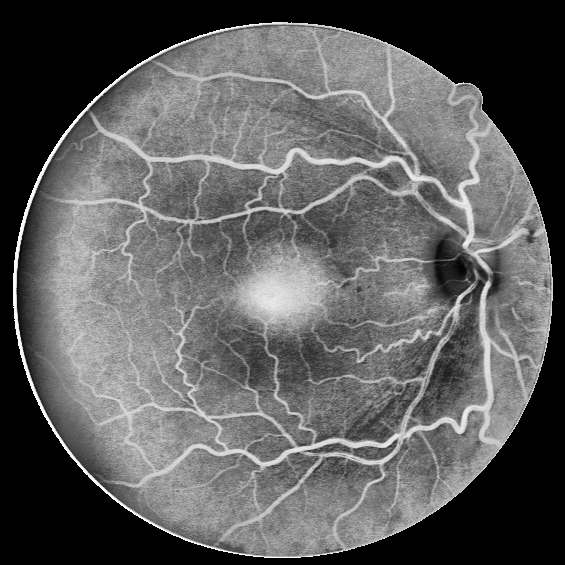};
  \draw[red, line width=0.5pt] (axis cs:412,339) rectangle (axis cs:476,403);
\end{axis}
\begin{axis}[imgax, name=p1, at={(p0.north east)}, anchor=north west, xshift=0.012\figwidth, xmin=0, xmax=64, ymin=0, ymax=64,
    title={Patch}]
  \addplot graphics[xmin=0, xmax=64, ymin=0, ymax=64] {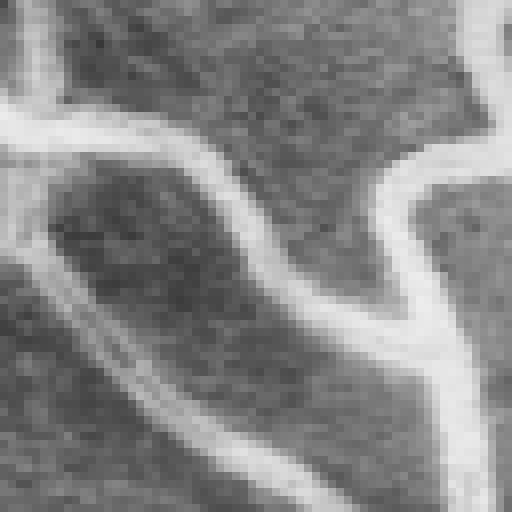};
\end{axis}
\begin{axis}[imgax, name=p2, at={(p1.north east)}, anchor=north west, xshift=0.012\figwidth, xmin=0, xmax=64, ymin=0, ymax=64,
    title={Target $y$}]
  \addplot graphics[xmin=0, xmax=64, ymin=0, ymax=64] {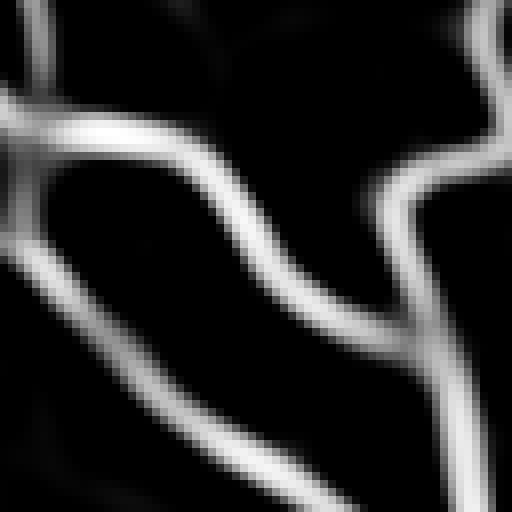};
\end{axis}
\begin{axis}[imgax, name=p3, at={(p2.north east)}, anchor=north west, xshift=0.012\figwidth, xmin=0, xmax=64, ymin=0, ymax=64,
    title={Discovered $\hat{y}$}]
  \addplot graphics[xmin=0, xmax=64, ymin=0, ymax=64] {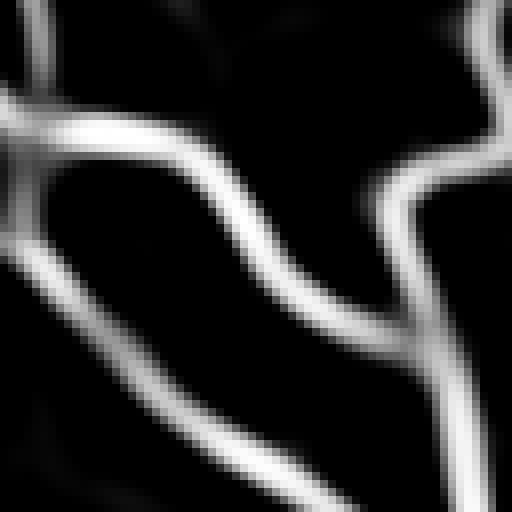};
  \node[anchor=north, yshift=-3pt, font=\scriptsize] at (axis cs:32.0,0) {rel.\ MSE $= 5.07\times 10^{-3}\%$};
\end{axis}
\begin{axis}[imgax, name=p4, at={(p3.north east)}, anchor=north west, xshift=0.012\figwidth, xmin=0, xmax=64, ymin=0, ymax=64,
    title={$y-\hat{y}$}]
  \addplot graphics[xmin=0, xmax=64, ymin=0, ymax=64] {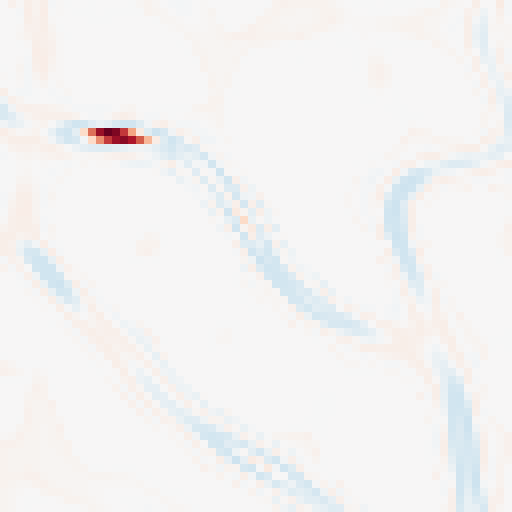};
\end{axis}
\begin{axis}[name=cb, at={(p4.north east)}, anchor=north west, xshift=0.012\figwidth,
    scale only axis, width=0.014\figwidth, height=0.16\figwidth, font=\scriptsize,
    xmin=0, xmax=1, ymin=-0.03863, ymax=0.03863, xtick=\empty, yticklabel pos=right,
    scaled y ticks=false, yticklabel style={
    /pgf/number format/fixed,
    /pgf/number format/precision=3
},axis line style={line width=0.4pt}, tick style={line width=0.4pt}]
  \addplot graphics[xmin=0, xmax=1, ymin=-0.03863, ymax=0.03863] {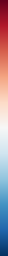};
\end{axis}

\end{tikzpicture}
    \caption{
        Discovery of vesselness $\mathcal{V}$ on $\SE(2)$ for a retinal image. Rel. MSE $< 0.01\%$.
    }
    \label{fig:se2_discovery}
\end{figure}

On the orientation score of a retinal image at scale $\sigma = 3$, we consider the convexity $\mathcal{C}$, structureness $\mathcal{S}$, anisotropy $\mathcal{R}$  and vesselness $\mathcal{V}$ (Eq.~(\ref{eq:V}),  Table~\ref{tab:wavelet_targets}).
We use the metric $\mathrm{diag}(1, 4, 0.5)$ in the left-invariant frame, with the $0$-Cartan-Schouten connection (Prop.~\ref{prop:Cartan}). 
The first three are discovered exactly with $\hat\sigma = 3.00$. For $\mathcal{V}$ a visually indistinguishable approximation is found: cf.~Fig.~\ref{fig:se2_discovery}. \\[0pt]
\begin{table*}[h]
    \centering
    \setlength{\tabcolsep}{5pt}
\renewcommand{\arraystretch}{1.10}
\sisetup{
  exponent-product = {\scriptstyle\times},
  exponent-base    = {\scriptstyle 10},
  tight-spacing    = true,
}
\begin{tabular}{c S[table-format=1.2] S[table-format=1.2e-2] S[table-format=2.0] l}
    Target $y$ & $\hat{\sigma}$ & \text{Rel.\ MSE} & \shortstack[c]{K} & \text{Discovered} $\hat{y}$ \\
    \hline
    \multirow{2}{*}{$\displaystyle \mathcal{C} = (\delta f)_{22} + (\delta f)_{33}$} 
    & 3.00 & 0.00e+00 & 3 & $\displaystyle (\delta f)_{22} + (\delta f)_{33}$ \\
       & 2.96 & 3.05e-02 & 1 & $\displaystyle (\delta f)_{33}$ \\
    \hline
    \multirow{3}{*}{$\displaystyle \mathcal{S} = (\delta f)_{11}^2 + \left((\delta f)_{22} + (\delta f)_{33}\right)^2$}
   & 3.00 & 0.00e+00 & 7 & $\displaystyle \left((\delta f)_{33} + (\delta f)_{22}\right)^2 + \left((\delta f)_{11}\right)^2$ \\
   & 3.00 & 1.64e-11 & 4 & $\displaystyle \left((\delta f)_{22} + (\delta f)_{33}\right)^2$ \\
   & 2.98 & 2.42e-02 & 2 & $\displaystyle \left((\delta f)_{33}\right)^2$ \\
    \hline
    \multirow{2}{*}{$\displaystyle \mathcal{R} = \frac{(\delta f)_{11}}{(\delta f)_{22} + (\delta f)_{33}}$} 
   & 3.00 & 0.00e+00 & 5 & $\displaystyle (\delta f)_{11}  \,/\,  \left((\delta f)_{22} + (\delta f)_{33}\right)$ \\
   & 2.68 & 1.00e+00 & 2 & $\displaystyle \left((\delta f)_{131}\right)^2$ \\
       \hline
\multirow{4}{*}{$\displaystyle\begin{gathered}\mathcal{V} = \operatorname{UnitStep}(\mathcal{C}) \\\quad \cdot \exp\left(-\frac{\mathcal{R}^2}{2\sigma_1^2}\right) \\\quad \cdot \left(1-\exp\left(-\frac{\mathcal{S}}{2\sigma_2^2}\right)\right)\end{gathered}$}
    & 3.00 & 4.90e-05 & 30 & $\displaystyle \operatorname{sstep}(\mathcal{C} - 0.18)\, \Big(\frac{(\delta f)_{11}^2}{0.046^2} + $ \\
    & & & & $(0.043\, \mathcal{C} - 0.0035)^2 \cdot$\\
    & & & & $(\mathcal{C} + (\delta f)_{11} - 9.5)^2 + 0.0033\Big)$\\
    
   & 3.00 & 7.49e-03 & 8 & $\displaystyle \operatorname{sstep}( 0.072\left( \mathcal{C}-2.4)\right)$ \\
   & 3.00 & 1.95e-01 & 3 & $\displaystyle (\delta f)_{33}  \cdot  0.17$ \\
  
\end{tabular}

    \caption{
        Differential invariants on $\SE(2)$ discovered by symbolic regression. Expressions $\hat y$, scales $\hat\sigma$, relative MSEs, and complexities $\mathrm{K}$. The first 3 targets are discovered exactly. In the discovered $\mathcal{V}$ equations, $\mathcal{C}$, $\mathcal{R}$, $\mathcal{S}$ are not given in the search (else $\mathcal{V}$ would be found with RMSE $10^{-12}$), $\mathrm{sstep}(x) = 1/(1+e^{-20x})$ approximates the unit step.
    }
    \label{tab:wavelet_targets}
\end{table*}
    
\section{Conclusion}

We generalized gauge frames and gauge derivatives to Riemannian manifolds equipped with an affine connection $\nabla$, and showed in Theorem~\ref{eq:gauge_derivatives_equivariant} that gauge derivatives are equivariant with respect to $\Isom(\calG) \cap \Aff(\nabla)$.
We further specialised that theorem to torsion free Levi-Civita connections and curvature free Cartan connections in respectively Cor.~\ref{cor:LC} and Prop.~\ref{prop:Cartan}.

Therefore, symbolic regression with only gauge derivatives and constants as building blocks searches over expressions that, by construction, respect the symmetries of the domain.

Using PySR, we discovered cornerness, the Laplacian, and a 
variant of cornerness on $\R^2$, and the convexity, structureness and anisotropy on $\SE(2)$.
All six cases were found exactly from $\approx 10^{28}\text{ to }10^{33}$ expressions, at the correct scale, and the Pareto fronts show simpler approximations.
Our promising feasibility studies also have limitations that we will tackle in future work:
The targets are generated from known gauge-derivative expressions, so they rediscover instead of discovering new operators, 
and search queries were performed on single images.

\begin{credits}
    \if\anonymous0
    \subsubsection{\ackname} 
    The Dutch Research Council (NWO) is gratefully
    acknowledged for financial support via VIC.202.031 (Duits, Geometric learning for Image Analysis \href{https://www.nwo.nl/en/projects/vic202031}{www.nwo.nl/en/projects/vic202031}).
    \fi
    
\end{credits}

\bibliographystyle{auxil/splncs04}
\bibliography{src/main}

\end{document}